 \documentclass[letterpaper,10pt,conference]{ieeeconf}

\IEEEoverridecommandlockouts
\usepackage{cite}
\usepackage{amsmath,amssymb}
\usepackage{booktabs,tabularx,array}
\usepackage{graphicx}
\usepackage{xcolor}
\usepackage[hyphens]{url}
\usepackage[hidelinks]{hyperref}
\usepackage{cuted}
\usepackage{capt-of}
\usepackage{multirow}
\usepackage{dblfloatfix}
\usepackage{placeins}

\newcommand{\cmark}{\textcolor{green!60!black}{\checkmark}}
\newcommand{\pmark}{\textcolor{orange}{$\sim$}}
\newcommand{\xmark}{\textcolor{red}{$\times$}}

\newcolumntype{Y}{>{\raggedright\arraybackslash}X}
\renewcommand{\arraystretch}{1.08}

\newcommand{\review}[1]{#1}

\title{\LARGE \bf
EXOperation: Teaching a Dexterous Robot Hand from Within
}

\newif\ificrafinal
\icrafinaltrue
\ificrafinal
  \author{Hughson Wong$^{*}$\quad Hongyi Fan$^{*}$\quad Yue Yang\quad Thomas Chang\\
    Siddharth Ghodasara\quad Quanliang Xie\quad Luyang Hu$^{\dagger}$\quad Quanting Xie$^{\dagger}$%
    \thanks{$^{*}$Equal contribution. \enspace $^{\dagger}$Equal advising.}%
    \thanks{\raggedright All authors are with Origami Robotics.\newline
    Email: \texttt{\{\href{mailto:hughsonw@origami-robotics.com}{hughsonw}, \href{mailto:mike@origami-robotics.com}{mike}, \href{mailto:julie@origami-robotics.com}{julie}, \href{mailto:thomasc@origami-robotics.com}{thomasc}, \href{mailto:siddharth@origami-robotics.com}{siddharth},
    \mbox{\href{mailto:ryan@origami-robotics.com}{ryan}, \href{mailto:hulu@origami-robotics.com}{hulu}, \href{mailto:quanting@origami-robotics.com}{quanting}\}@origami-robotics.com}}.}%
    \thanks{This work has been submitted to the IEEE for possible publication. Copyright may be transferred without notice, after which this version may no longer be accessible.}}
\else
  \author{Anonymous Authors}
\fi

\begin{document}
\maketitle
\thispagestyle{empty}
\pagestyle{empty}

\begin{strip}
\centering
\includegraphics[width=0.96\textwidth]{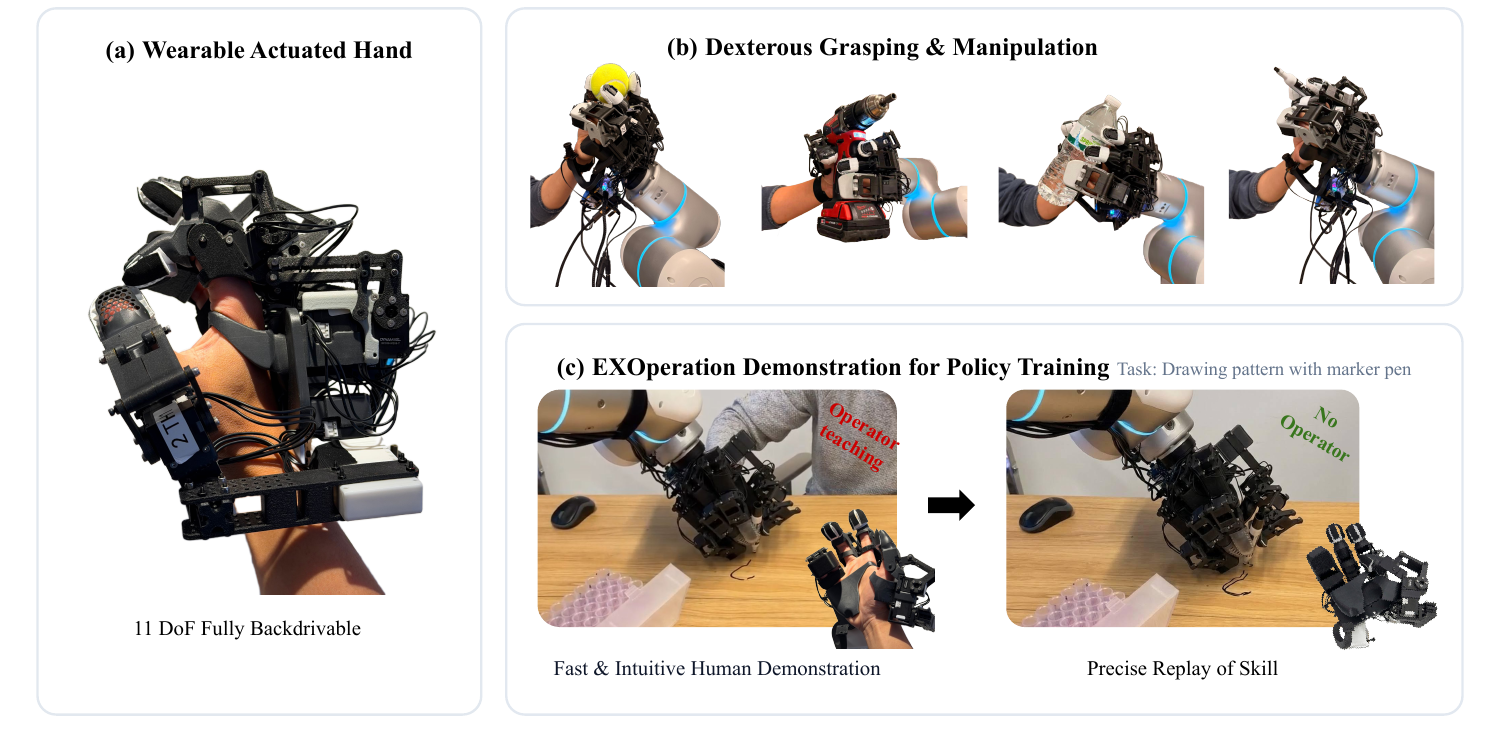}
\captionof{figure}{Exoperation system and capabilities. The same actuated hand and arm are used for human demonstration and robot execution. (a) The operator wears the 11-DoF robot hand. (b) Representative grasps and manipulation of everyday objects. (c) The demonstration-to-replay workflow for a marker-drawing task. Insets show the hand in the worn and empty configurations.}
\label{fig:teaser}
\end{strip}
\begin{abstract}
\looseness=-1
Teleoperation collects demonstrations on the deployment robot but
remains slow and prone to failure, while many UMI-style interfaces
simplify collection at the cost of an embodiment gap. We present
Exoperation, which closes this gap by making the demonstration
interface and the execution hardware the same object: a fully
3D-printed 11-DoF hand, under \$1,300 per hand, that the operator
wears on a gravity-compensated arm and uses to move the robot from
within. With finger-servo torque disabled, the operator physically
guides the hand and arm while their built-in encoders record the 11
hand and 7 arm joint coordinates, so demonstrations are captured
directly in robot joint coordinates without retargeting, and direct
mechanical guidance preserves contact feedback. On an adapted POMDAR
benchmark, one operator using Exoperation succeeded in 303/320 trials
(94.7\%), and another teleoperating the same robot succeeded in 34/340
(10.0\%). Exoperation succeeded on 16 of 17 setups and skipped the scissors
task. Teleoperation succeeded on seven. Across the seven setups
completed by both interfaces, the unweighted mean of per-setup
successful-attempt completion time is 15.7~s for Exoperation versus
41.3~s for teleoperation, approximately 62\% shorter. Because
demonstrations are recorded in robot joint coordinates, they are
directly executable: open-loop replay reproduces three multi-stage
bimanual tasks of 23--60~s, including a drawer task with a hand-to-hand
handoff and a two-tier cup stack. Across three single-arm tasks, policies
trained on fewer than 100 demonstrations per task achieved 70--80\%
success in 10 rollouts per task. Collection took 66--82~min per task,
excluding rest.
\end{abstract}

\section{Introduction}
\label{sec:introduction}

Behavioral cloning has transformed manipulation with parallel-jaw grippers. Given a few hundred human demonstrations, policies now fold laundry, cook, and assemble parts~\cite{diffusionpolicy,aloha,umi}, and the capability of these systems has grown with the volume of demonstrations behind them. Multi-fingered hands promise far more: in-hand reorientation, finger gaiting, and tool use. Progress with these hands has been slower, and usable demonstrations remain scarce. Collecting demonstrations for a multi-fingered hand is often slow, unreliable, and indirect, making data collection a major bottleneck.

Demonstrations for dexterous hands currently come from three main sources, with complementary limitations. Egocentric human video provides abundant hand-motion data~\cite{egodex}, but estimated poses degrade under occlusion and require mapping between human and robot morphologies. Such data can support pretraining, but deployment often still requires robot demonstrations. Teleoperation~\cite{dexpilot,bunny,aloha} records robot data, but common glove- and vision-based interfaces lack direct contact feedback, making precise manipulation difficult. Failed attempts, especially late in a long task, increase the cost of collection. Wearable and handheld interfaces enable intuitive physical interaction, using sensorized gloves~\cite{dexcap} or mechanisms shaped like the target hand~\cite{umi,dexumi,dexop,dexexo,realdexumi}, but the recorded observations and motions can still differ from those of the deployed robot. DexUMI, for example, requires inpainting to remove the operator's hand from recorded images~\cite{dexumi}. Separate sensing hardware and mappings between glove or exoskeleton measurements and robot joint states can introduce sensor noise, calibration requirements, and residual errors. Exoperation records joint states directly through the deployed robot's own encoders, avoiding a separate proprioceptive mapping; its camera views are used without visual inpainting.

We propose Exoperation, a wearable robot hand that serves as its own demonstration interface (Fig.~\ref{fig:teaser}). The operator wears the 11-DoF actuated hand like a glove, with their fingers inside its finger shells. Backdrivable linkages allow direct guidance while the finger motors remain torque-off. A gravity-compensated arm follows the operator's motion, and the arm and hand encoders record the robot's joint state. After the operator withdraws their hand, the same robot can replay the trajectory or execute a policy trained from the demonstrations.

This design shares the kinematics, contact surfaces, and sensing hardware between collection and execution. Joint trajectories are recorded directly in actuator coordinates, eliminating human-to-robot retargeting. The robot's fingertips touch the objects in both stages, and the operator feels contact through the mechanism while teaching. The same encoders and cameras provide observations for demonstration and deployment. Physical guidance therefore combines direct feedback with robot data, reducing the coordination and interpretation required when an operator steers a separate robot through an interface.

Our contributions are: (i) a low-cost, 3D-printed 11-DoF hand whose backdrivable fingers support both wearable demonstration and motorized execution; (ii) Exoperation, a data collection system that records arm and hand trajectories for direct replay and policy learning on the same robot; and (iii) a demonstration dataset and evaluations covering POMDAR, long-horizon replay, and three policy-learning tasks. The \review{adapted POMDAR evaluation} compares wearable and teleoperated collection on the same robot; long-horizon and policy-learning demonstrations are collected through Exoperation. We plan to release the hardware designs, firmware, software, and demonstration data after the preprint is posted.

We evaluate Exoperation in Sec.~IV. \review{On an adapted POMDAR protocol~\cite{pomdar}, with a standardized $90^{\circ}$ endpoint for continuous tasks, Exoperation achieves a pooled trial success rate of 94.7\% versus 10.0\% for same-robot teleoperation, with successful attempts on 16 of 17 setups versus 7. Across the seven setups completed by both interfaces, the unweighted mean of per-setup successful-attempt completion time decreases from 41.3\,s with teleoperation to 15.7\,s with Exoperation, a reduction of approximately 62\%; equivalently, teleoperation takes 2.6 times as long on this metric} (Sec.~IV-A, IV-B). We also present visual comparisons of long-horizon demonstrations and robot replays (Sec.~IV-C), and train policies for three manipulation tasks from fewer than 100 demonstrations each. Collection takes 66--82~min per task excluding rest, and the policies achieve 70--80\% success in 10 rollouts per task (Sec.~IV-D). These results support shared-embodiment physical teaching as a way to reduce the data-collection bottleneck for dexterous hands.

\begin{table*}[!t]
\centering
\caption{Data collection interfaces for dexterous hands.}
\label{tab:related}
\small
\setlength{\tabcolsep}{3pt}
\begin{tabular*}{\textwidth}{@{\extracolsep{\fill}}llccccccc@{}}
\toprule
\multirow{2}{*}{Category} & \multirow{2}{*}{Work} & \multirow{2}{*}{Hand DoF} & \multicolumn{4}{c}{Embodiment gap} & \multirow{2}{*}{Haptic feedback} & \multirow{2}{*}{Ease of learning} \\
\cmidrule(lr){4-7}
 & & & Kinematic & Contact & Vision & Sensor & & \\
\midrule
\multirow{2}{*}{Teleoperation} & DexPilot~\cite{dexpilot} & full & \xmark & \cmark & \cmark & \cmark & \xmark & \xmark \\
 & Bunny-VisionPro~\cite{bunny} & full & \xmark & \cmark & \cmark & \cmark & \pmark & \xmark \\
\midrule
\multirow{5}{*}{UMI-style} & DexCap~\cite{dexcap} & full & \xmark & \xmark & \xmark & \xmark & \cmark & \cmark \\
 & UMI~\cite{umi} & 1 & \cmark & \cmark & \cmark & \xmark & \pmark & \cmark \\
 & DexUMI~\cite{dexumi} & 6 / 12 & \pmark & \xmark & \xmark & \pmark & \pmark & \cmark \\
 & DEXOP~\cite{dexop} & 7--12 & \cmark & \cmark & \cmark & \pmark & \pmark & \cmark \\
 & RealDexUMI~\cite{realdexumi} & 6 & \cmark & \cmark & \cmark & \cmark & \xmark & \cmark \\
\midrule
\textbf{Exoperation} & \textbf{Ours} & \textbf{11} & \cmark & \cmark & \cmark & \cmark & \cmark & \cmark \\
\bottomrule
\end{tabular*}
\par\vspace{6pt}
\begin{minipage}{\textwidth}\footnotesize\raggedright
\textit{Note.} \cmark: no gap, direct haptic feedback, or easy to learn; \pmark: partial; \xmark: gap present, no haptic feedback, or difficult to learn. Kinematic gap refers to the hand only. Sensor gap compares encoder/proprioceptive measurements across collection and deployment; \pmark{} denotes partial alignment through separate proprioceptive hardware or mapping. Hand DoF counts demonstrated and recorded hand degrees of freedom (\emph{full}: the operator's whole hand, retargeted). Ease of learning refers to how quickly an operator becomes proficient after brief practice. Bunny-VisionPro's vibrotactile feedback is marked partial.
\end{minipage}
\end{table*}

\section{Related Work}
\label{sec:related}

\noindent\textbf{Learning from human hand data.} Human video datasets offer large-scale observations of hand motion: EgoDex~\cite{egodex} contains 829 hours of egocentric manipulation video with tracked hand poses, while Ego-Exo4D~\cite{egoexo4d} contains 1{,}286 hours of combined first- and third-person video and supports 3D hand-pose benchmarks. Visual pose estimation remains imperfect: a HaMeR-based ensemble reports 30.52\,mm MPJPE and 9.30\,mm PA-MPJPE on the Ego-Exo4D challenge~\cite{hamer,hamer_egoexo}. EgoDex separately reports degraded tracking under heavy occlusion and very fast motion~\cite{egodex}. These resources provide useful human-motion priors, but estimated poses alone do not directly specify robot joint commands or interaction forces.

\noindent\textbf{Teleoperation of dexterous hands.} Teleoperation tracks the operator's hand with cameras~\cite{dexpilot,anyteleop} or a headset~\cite{bunny,television}, or reads it through a data glove, and retargets it to the robot hand. The deployment robot makes contact, so demonstrations are recorded on the execution hardware. Contact feedback varies across interfaces. Bunny-VisionPro provides vibrotactile cues~\cite{bunny}, while many interfaces rely primarily on visual feedback. Such cues do not directly transmit interaction forces through a mechanical linkage. Contact-rich actions such as in-hand reorientation can therefore require the operator to infer contact from visual or mediated feedback while controlling the remote hand. In Sec.~\ref{sec:experiments} we use same-hand teleoperation as the baseline.

\noindent\textbf{Retargeting across morphologies.} Whenever the demonstrating hand differs from the executing hand, the motion must be retargeted, and many algorithms exist for doing so~\cite{dexpilot,anyteleop}. Retargeting seeks to preserve motion across morphologies, but does not generally preserve contact geometry or forces. Two hands that differ in link length, joint axis or joint limit reach the mapped posture with fingertips at different points on the object, with different contact patches and different forces, and some human grasps have no counterpart on the robot hand at all; no mapping between two morphologies is lossless. This is why much recent work treats the retargeted motion only as a seed and recovers the missing contact in simulation, training a reinforcement-learning policy that is rewarded for the task rather than for tracking the human~\cite{dexh2r,dexmachina}. Exoperation has no retargeting step: the demonstrating hand and the executing hand are the same object, so joint coordinates, contact surfaces, and joint limits are shared by construction.

\noindent\textbf{Wearable and handheld capture devices.} These devices make a different trade-off, allowing the operator to manipulate objects through a handheld or worn interface. UMI~\cite{umi} mounts a camera on a handheld gripper, and DexCap~\cite{dexcap} records the operator's fingers with electromagnetic gloves. DexUMI~\cite{dexumi} and DEXOP~\cite{dexop} use wearable capture mechanisms matched to the target hand. DexEXO~\cite{dexexo} uses a six-DoF passive hand designed to match the deployed ROHand's visual appearance, contact geometry, and kinematics, with calibrated mapping from exoskeleton measurements to actuator commands. RealDexUMI~\cite{realdexumi} reuses the actuated end effector during collection and deployment, with the operator's glove commanding its six DoF. Related wearable interfaces also explore hand-over-hand teaching, tactile sensing, and force feedback~\cite{hiro,mile,dexmouse}. These systems differ in dexterity, sensing, and how contact feedback reaches the operator; matched passive mechanisms need not introduce a contact-geometry mismatch. Table~\ref{tab:related} summarizes the interfaces. Exoperation records arm and hand actuator states directly while the operator backdrives the same 11-DoF motorized hand used for execution.

\noindent\textbf{Open-source dexterous hands.} Low-cost, 3D-printed hands have made dexterous manipulation research accessible: LEAP Hand~\cite{leap} (16 DoF, joint-mounted Dynamixel servos, about \$2,000), RUKA~\cite{ruka} (15 DoF, tendon-driven, under \$1,300) and ORCA~\cite{orca} (17 DoF, tendon-driven, about 2,000 CHF) all ship with design files and assembly instructions. The 11-DoF Exoperation hand uses Dynamixel actuators and a 3D-printed structure and costs under \$1,300. Unlike these hands, Exoperation is also designed to be worn by the operator during data collection.

\begin{figure}[!t]
\centering
\includegraphics[width=\columnwidth]{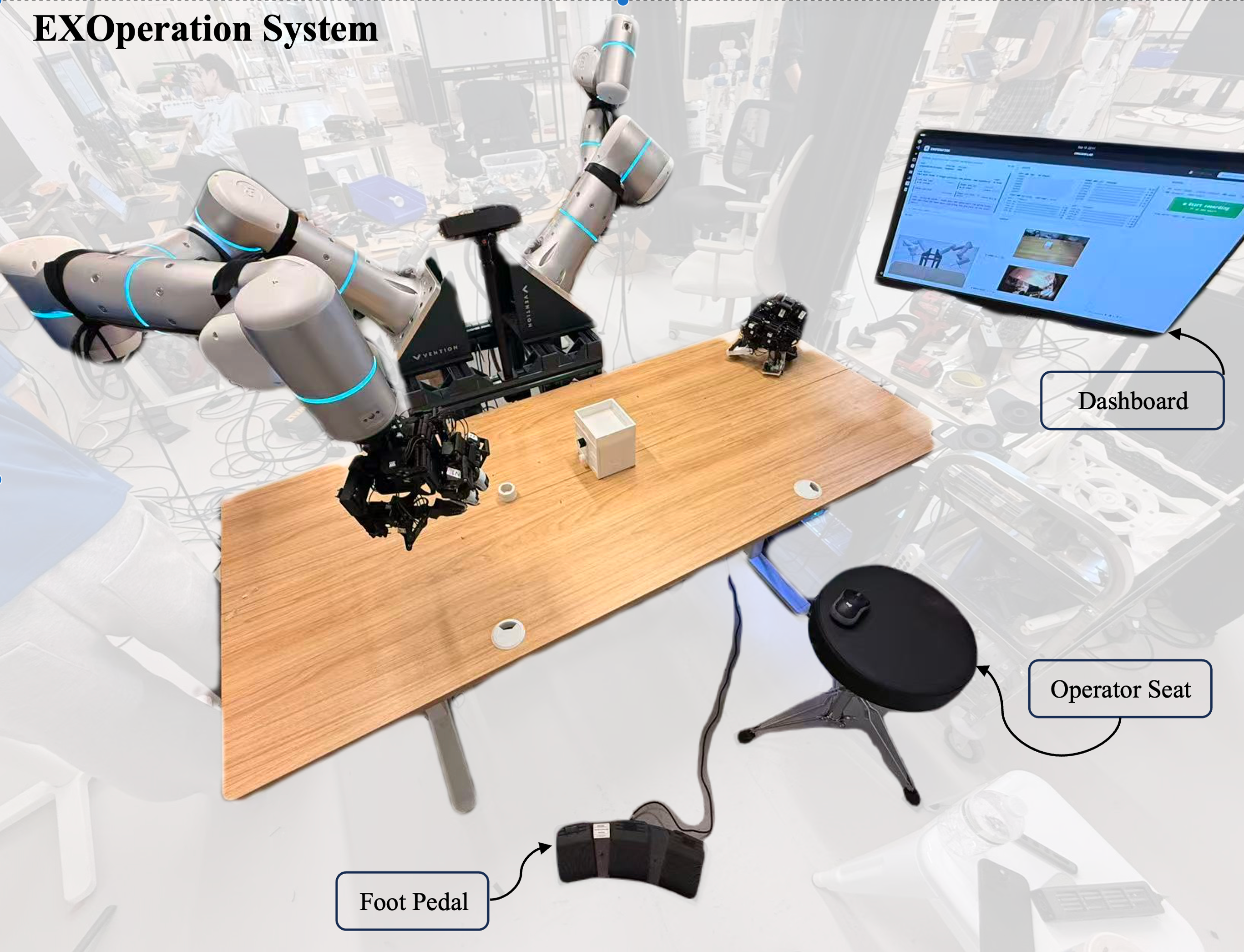}
\caption{\review{The EXOperation workstation, with the operator seat, foot
pedal and dashboard labeled. The operator wears the robot hand and moves the
arm directly, so the hand that records a demonstration is the hand that later
executes it.}}
\label{fig:system}
\end{figure}

\section{System Design}
\label{sec:system}

\review{EXOperation collects demonstrations on the robot that executes them
(Fig.~\ref{fig:system}). The workstation carries two gravity-compensated arms,
each ending in a wearable robot hand, together with a foot pedal and a
dashboard. The operator places a hand inside the robot hand and moves the
coupled arm and hand assembly directly, so the trajectory comes from the
operator's own limb rather than from a controller tracking a separate input
device, and the joint angles logged during a take are already the robot's own.
The foot-pedal interface starts and stops recording and allows the operator to accept or discard each demonstration while keeping both hands on the robot, as detailed in Sec.~III-C. The dashboard carries the live camera views and
triggers replay of an accepted take. No kinematic retargeting appears anywhere
in this path, so a take can be replayed or used to train a visuomotor policy
exactly as recorded. The policy-learning experiments use the right arm and hand; the joint H4/H5 benchmark setup and the long-horizon replay examples use both arms.}

\subsection{Wearable Motorized Hand}

\begin{figure}[!t]
\centering
\includegraphics[width=0.675\columnwidth]{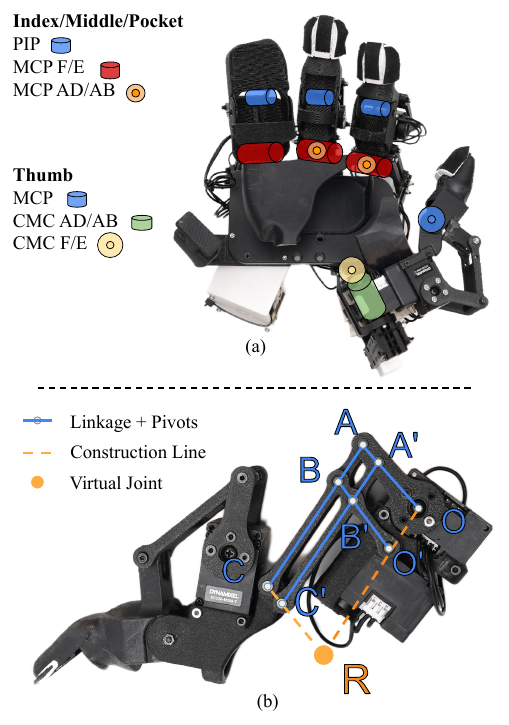}
\caption{Actuated joints and remote-center transmission of the Exoperation hand. (a) The index and middle fingers each provide MCP flexion/extension, MCP abduction/adduction, and PIP flexion/extension. The shared ring--little-finger pocket provides MCP and PIP flexion/extension, and the thumb provides two CMC axes and MCP flexion/extension, for 11 actuated degrees of freedom. The long-finger DIP joints and thumb IP joint are fixed in flexion. (b) The double-parallelogram linkage creates a virtual MCP center $R$; blue lines show the linkage and pivots, and dashed orange lines show its geometric construction.}
\label{fig:hand}
\end{figure}

\noindent\textbf{Overview and kinematics.} The Exoperation hand serves as both a wearable demonstration interface and the robot's actuated end effector. Eleven Dynamixel XC330-M288-T servos drive four finger modules through revolute linkages arranged on the dorsal side of the hand, preserving clearance between adjacent fingers. Eleven actuated joints are distributed over the four finger modules as labelled in Fig.~\ref{fig:hand}, an allocation that balances manipulation capability, finger motion within the shells, and actuator packaging.

\noindent\textbf{Remote-center transmission and fit.} The MCP flexion mechanism is designed to follow the wearer's knuckle motion, yet neighboring fingers leave little room to mount a motor beside the shell. We therefore use a double-parallelogram linkage that transfers rotation from a dorsal servo to a virtual pivot near the wearer's MCP joint, with no hardware at the pivot itself (Fig.~\ref{fig:hand}(b)). In the ideal linkage geometry, shell rotation follows servo-output rotation at a 1:1 ratio. The MCP abduction axis is arranged to pass through this virtual center. PIP motion is driven by a separate servo and four-bar linkage about a physical hinge. The ring--little-finger pocket uses the flexion mechanisms without abduction. The virtual center is registered to the dorsal surface of the hand, with padding intended to accommodate residual offsets between the mechanism and the wearer's anatomy. An adjustable thumb-base mount accommodates differences in thumb placement.

\noindent\textbf{Demonstration and execution.} During teaching, servo torque is disabled so the operator can backdrive the mechanism while the servos' 12-bit absolute encoders record output angles. The trajectory stays in robot actuator coordinates, requiring no retargeting. During replay, the same servos track it using current-based position control.

\begin{figure}[t]
\centering
\includegraphics[width=\columnwidth]{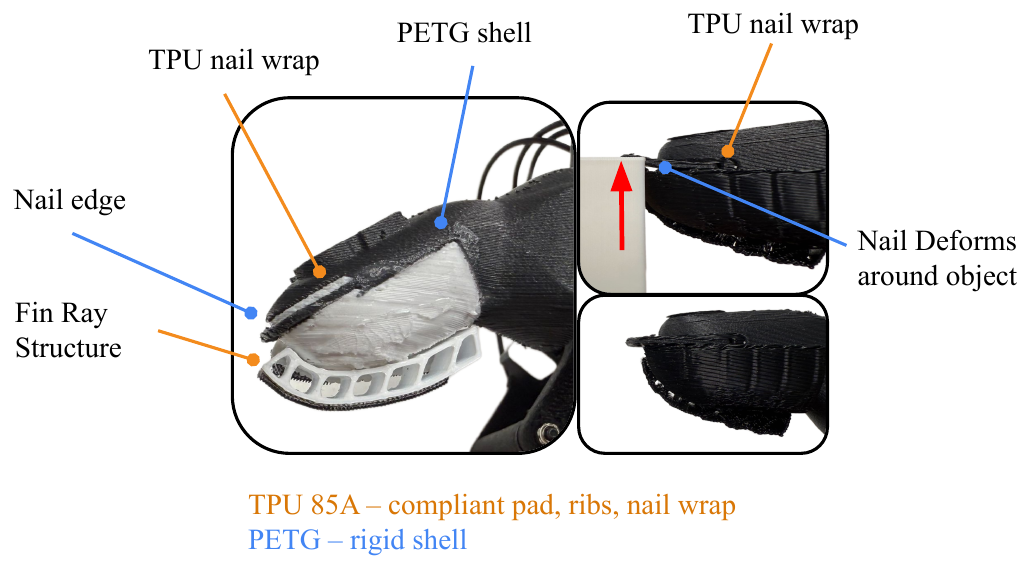}
\caption{Fingertip structure and compliance. Left: A rigid PETG shell supports a compliant TPU 85A pad with a nominal contact-layer thickness of 0.5--0.75\,mm. TPU Fin Ray ribs provide structural compliance, and TPU wraps the thin PETG nail edge. Right: Close-up views show the nail deforming during contact with an object (top) and its unloaded configuration (bottom).}
\label{fig:fingertips}
\end{figure}

\noindent\textbf{Contact surfaces.} The same robot fingertip surfaces contact objects during demonstration and execution (Fig.~\ref{fig:fingertips}). A PETG shell is co-printed with a TPU 85A pad, combining rigid support with compliant contact. PETG is selected for its interfacial adhesion to TPU during multi-material printing~\cite{kwon2021multittach}, allowing the pad, Fin Ray ribs, and nail wrap to be integrated with the shell. Since the TPU pad wraps over the nail, the nail flexes and deforms like a human nail. The elastic preload this creates lets small objects be grasped tightly and provides tactile feedback to the operator during teaching.

\noindent\textbf{Sensing, power, and fabrication.} A palm-facing camera is rigidly mounted to the hand structure, preserving its mounting geometry between demonstration and execution. A U2D2 interface connects the host to the Dynamixel TTL bus for joint-state acquisition and command transmission. The servos receive power through a distribution board from a supply set to 5\,V and rated for 15\,A. Structural components are 3D printed, and the assembled hand weighs approximately 800\,g, with a hardware cost of under \$1,300 per hand excluding the robot arm and the camera.

\subsection{Gravity-Compensated Arm}
The two Exoperation hands are mounted on a Flexiv Rizon 4 and a Rizon 4R, forming the bimanual system. During teaching, both arms run in a gravity-compensated Cartesian floating mode: each end effector moves freely under the operator's guidance, while null-space regulation maintains a predictable elbow configuration so that the operator can concentrate on guiding the hand. The arm joint encoders record the trajectories at the same rate as the hand joints.

\subsection{Operator Interface and Recording Workflow}
\review{A foot-pedal interface controls each demonstration while leaving both hands free. Holding the pedal releases the arm into floating mode and starts recording; releasing it holds the arm and ends the demonstration. Two additional pedals mark the demonstration as accepted or discarded. The arm then guides the worn hand back to a start posture randomized within a small region. Because a person is inside the hand during this motion, the return runs under low-stiffness joint impedance control with capped contact torque and velocity; the operator can stop it by holding the arm back, and any pedal press aborts it. The operator never takes the hand off between demonstrations.}

\subsection{Sensing and Recording}
\label{sec:sensing}
Each demonstration records arm and hand joint positions, velocities, and
torques, together with motor currents and three camera streams: a fixed
external ZED stereo camera and one wrist-mounted monocular fisheye camera (HBVCAM OV9782) per arm. Robot signals are sampled at 100\,Hz. The wrist cameras
run at 25\,Hz, and the recording grid is set to match them so that every row
carries one fresh wrist frame; the ZED runs at 30\,Hz and is nearest-sampled
onto the same grid. All streams are timestamped and stored with the pedal
state for each demonstration. The camera mounting is unchanged between
teaching and execution, and the recorded images are used without masking or
inpainting. Although all three camera streams are recorded, the
policy-learning experiments use only the front camera's left image and the
right-wrist view.

\section{Experiments}
\label{sec:experiments}

\begin{figure}[t]
\centering
\includegraphics[width=\columnwidth]{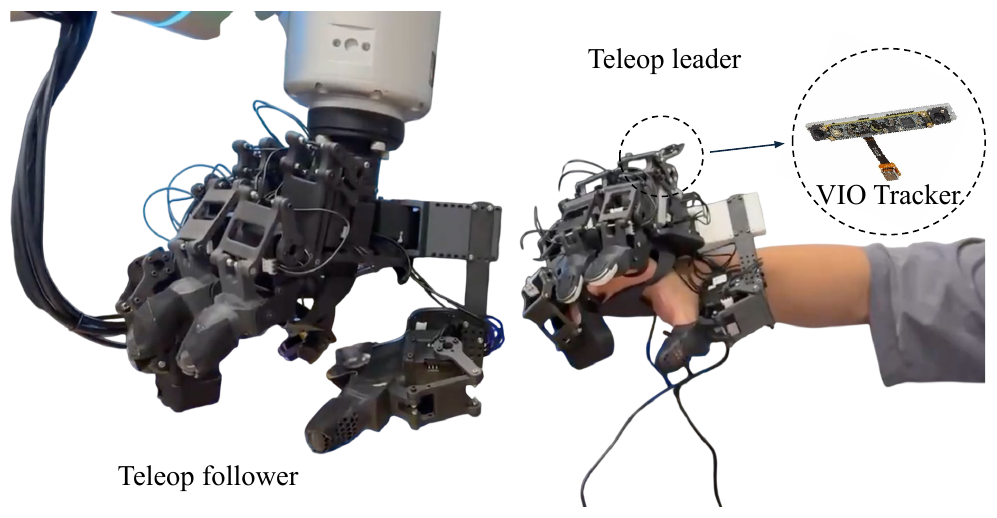}
\caption{Teleoperation baseline. An operator wears an identical leader hand (right) to control the robot-mounted follower hand (left). Finger control uses absolute joint-angle targets, while the OAK VIO kit (inset) tracks the leader wrist pose for relative wrist-pose control.}
\label{fig:teleoperation}
\end{figure}

We evaluate dexterous task execution, collection intuitiveness and efficiency, and long-horizon replay on the same hardware, followed by policy learning. All experiments use the hand and arm described in Sec.~\ref{sec:system}. The teleoperation baseline (Fig.~\ref{fig:teleoperation}) drives the same hand and arm from a second, identical hand worn by the operator. Leader-hand joint angles are mapped one to one to absolute joint-angle targets for the follower hand. An OAK visual-inertial odometry (VIO) kit provides the leader wrist's six-degree-of-freedom pose, which is used for relative wrist-pose control of the robot arm. Both conditions use the same follower hand and arm; they compare direct physical guidance with remote control through an identical wearable hand.

Four participants provided the human baseline. For each task, each completed five practice trials followed by 20 recorded trials; human success rates pool the recorded trials, and human completion times average the successful trials. Two additional operators evaluated the robot conditions separately, one using Exoperation and the other teleoperation, to avoid transfer of practice between interfaces. Neither robot operator had prior experience with either interface, and their hand sizes and physical capabilities were similar. For every attempted task, each robot operator likewise completed five practice trials followed by 20 recorded trials, matching the practice-and-test schedule used in POMDAR's robot evaluation~\cite{pomdar}. Because each robot condition used a different operator, individual differences cannot be separated fully from interface effects.

\begin{figure}[!t]
\centering
\review{\includegraphics[width=\columnwidth]{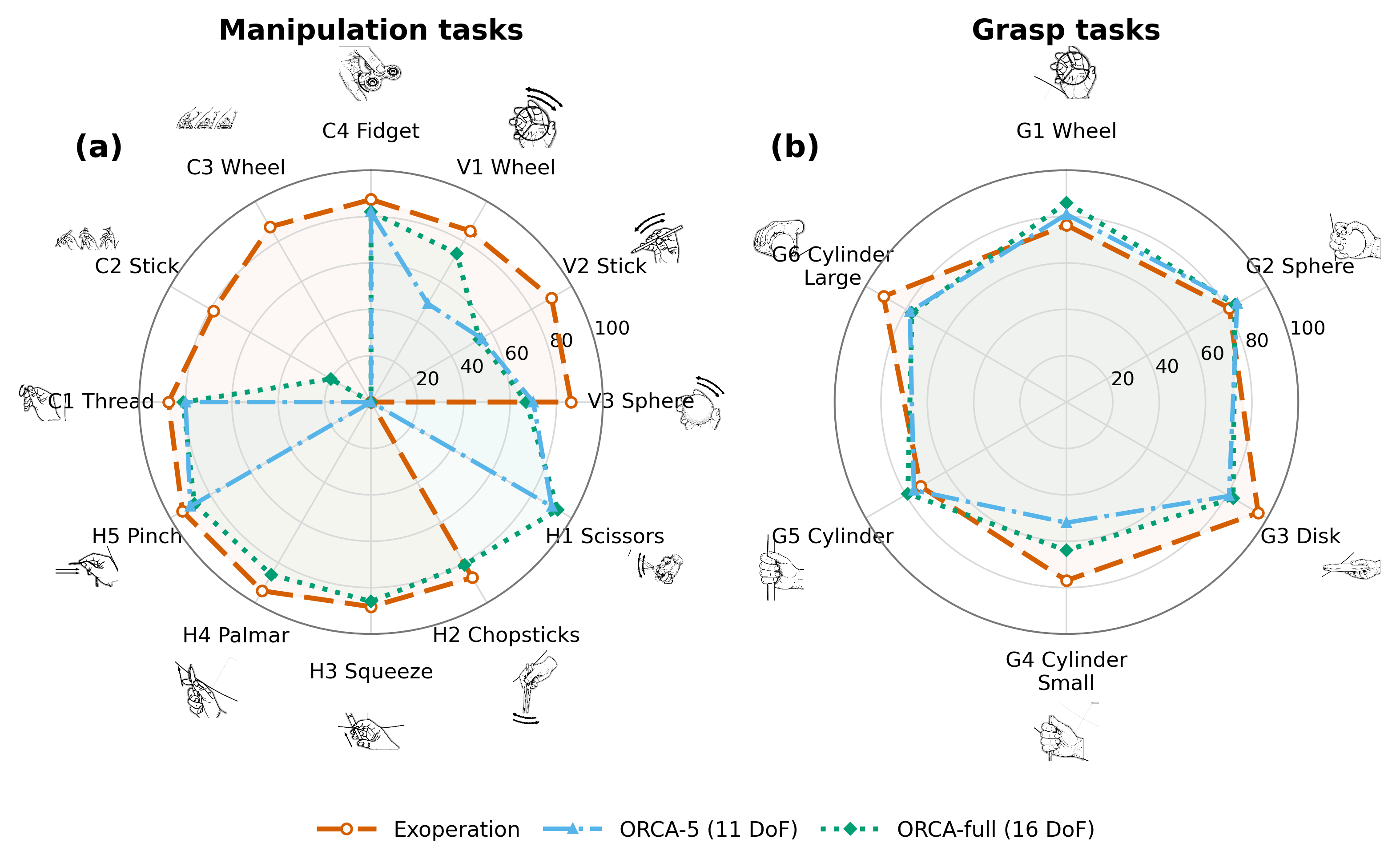}}
\caption{\review{Task-level POMDAR-form scores for Exoperation and the published ORCA-5 and ORCA-full results~\cite{pomdar}. Exoperation C1--C4 use the standardized $90^{\circ}$ endpoint defined in the text, whereas ORCA uses the original $360^{\circ}$ continuous-task protocol; their C1--C4 scores are therefore compared qualitatively. Scores are plotted as $100S$, where $S=1$ corresponds to full correctness at human-baseline speed; scores are not capped at 1. H1 was not attempted with Exoperation.}}
\label{fig:pomdar}
\end{figure}

\subsection{Dexterity}
We evaluate Exoperation on the 18 POMDAR tasks~\cite{pomdar}, comprising 12 manipulation tasks and six grasping tasks. \review{We use an adapted $90^{\circ}$ completion endpoint for C1--C4; H4 and H5 were performed jointly as one bimanual setup and are reported together in Table~\ref{tab:pomdar}, but retained as separate entries in Fig.~\ref{fig:pomdar} to match the original task taxonomy.} Each executable Exoperation setup was evaluated over 20 recorded trials. Exoperation succeeded in 303 of 320 recorded attempts. H1 was not attempted because the finger shell does not fit the scissor handle.

Fig.~\ref{fig:pomdar} compares Exoperation with the published ORCA-5 and ORCA-full results~\cite{pomdar,orca}. \review{Exoperation completes a broad range of manipulation and grasping tasks. For C1--C4, reaching the standardized $90^{\circ}$ endpoint is treated as full task completion. The continuous-task comparison with ORCA is therefore qualitative, as are the broader comparisons because the systems differ in hand design, control interface, and experimental setup.}

\subsection{Collection Intuitiveness and Efficiency}
\label{sec:intuitiveness}
\review{We use the POMDAR scoring form
$S=0.8C+0.2(T_{\mathrm{human}}/T_{\mathrm{system}})$, which is not capped at
1~\cite{pomdar}. Our continuous-task evaluation adapts the original
$360^{\circ}$ protocol to a standardized $90^{\circ}$ task endpoint. Reaching
that endpoint is full completion and is assigned $C=1$; human and system times
are measured over the same $90^{\circ}$ interval. For each C task, the reported
score is $\bar S=p_{\mathrm{success}}[0.8+0.2(T_{\mathrm{human}}/
\bar T_{\mathrm{system}})]$, where $\bar T_{\mathrm{system}}$ averages
successful attempts and failed trials contribute zero. This gives $100S=87.39$,
$78.58$, $87.25$, and $87.37$ for C1--C4, respectively; C2 is lower because
18 of its 20 trials succeed.}
\begin{table}[t]
\centering
\caption{\review{Adapted POMDAR performance: Exoperation versus same-hand teleoperation.}}
\label{tab:pomdar}
\footnotesize

\setlength{\tabcolsep}{2.2pt}
\begin{tabularx}{\columnwidth}{@{}Ycc@{}}
\toprule
Task & \shortstack{Success\\EXO\,/\,TeleO} & \shortstack{Time (s)\\Human\,\textbar\,EXO\,/\,TeleO} \\
\midrule
V1 Wheel & \textbf{95\%}\,/\,40\% & \review{9.3\,\textbar\,\textbf{19}\,/\,39} \\
V2 Stick & \textbf{100\%}\,/\,30\% & \review{8.9\,\textbar\,\textbf{18}\,/\,30} \\
V3 Sphere & \textbf{95\%}\,/\,30\% & \review{7.6\,\textbar\,\textbf{14}\,/\,58} \\
\midrule
C1 Thread & \textbf{100\%}\,/\,0\% & \review{3.4\,\textbar\,\textbf{9.2}\,/\,--} \\
C2 Stick & \textbf{90\%}\,/\,0\% & \review{3.4\,\textbar\,\textbf{9.3}\,/\,--} \\
C3 Wheel & \textbf{100\%}\,/\,0\% & \review{3.3\,\textbar\,\textbf{9.1}\,/\,--} \\
C4 Fidget & \textbf{100\%}\,/\,0\% & \review{3.5\,\textbar\,\textbf{9.5}\,/\,--} \\\midrule
H1 Scissors\textsuperscript{a} & --\,/\,0\% & \review{7.0\,\textbar\,--\,/\,--} \\
H2 Chopsticks & \textbf{100\%}\,/\,0\% & \review{6.1\,\textbar\,\textbf{16.5}\,/\,--} \\
H3 Squeeze & \textbf{100\%}\,/\,0\% & \review{5.2\,\textbar\,\textbf{12.6}\,/\,--} \\
H4/5 Palmar/pinch\textsuperscript{b} & \textbf{100\%}\,/\,0\% & \review{3.5\,\textbar\,\textbf{5.0}\,/\,--} \\
\midrule
G1 Wheel & \textbf{85\%}\,/\,20\% & \review{10.8\,\textbar\,\textbf{22}\,/\,25} \\
G2 Sphere & \textbf{90\%}\,/\,20\% & \review{9.6\,\textbar\,\textbf{19}\,/\,24} \\
G3 Disk & \textbf{100\%}\,/\,20\% & \review{6.2\,\textbar\,\textbf{8}\,/\,32} \\
G4 Cylinder, small & \textbf{80\%}\,/\,10\% & \review{8.1\,\textbar\,\textbf{10}\,/\,81} \\
G5 Cylinder & \textbf{80\%}\,/\,0\% & \review{9.2\,\textbar\,\textbf{17}\,/\,--} \\
G6 Cylinder, large & \textbf{100\%}\,/\,0\% & \review{7.8\,\textbar\,\textbf{14}\,/\,--} \\
\midrule
\textbf{Overall} & \textbf{94.7\%}\,/\,10.0\% & \review{8.6\,\textbar\,\textbf{15.7}\,/\,41.3} \\
\textbf{Setups completed} & \textbf{94.1\%}\,/\,41.2\% & -- \\
\bottomrule
\end{tabularx}
\par\vspace{6pt}
\begin{minipage}{\columnwidth}\footnotesize\raggedright
\review{\textit{Note.} EXO: Exoperation; TeleO: teleoperation; Human: human baseline. Success is per trial; for C1--C4, success means reaching the standardized $90^{\circ}$ endpoint. Times average successful trials only. Bold marks the best available EXO/TeleO result. Overall success pools all trials; overall time is the unweighted mean over seven shared setups (V1--V3, G1--G4). --: unattempted or no successful trials.}
\par\textsuperscript{a} H1: EXO finger shells do not fit the scissor handles.
\par\textsuperscript{b} H4/H5 share trials and timing.
\end{minipage}
\end{table}

\review{Table~\ref{tab:pomdar} reports trial success and successful-attempt completion time. Exoperation succeeds in 303 of 320 trials (94.7\%), compared with 34 of 340 (10.0\%) for teleoperation. Exoperation omitted the 20 scissors trials (H1) because the finger shell did not fit the handle. Exoperation achieves at least one successful attempt on 16 of 17 setups, compared with 7 for teleoperation. Across the seven setups completed by both interfaces (V1--V3 and G1--G4), we first average completion times over successful attempts within each setup and then take the unweighted mean across setups. This gives 8.6\,s for the human baseline, 15.7\,s for Exoperation, and 41.3\,s for teleoperation. Exoperation therefore requires 1.8 times the human-baseline time, while teleoperation requires 2.6 times the Exoperation time. The interface timing comparison excludes failed attempts, resets, accept/discard decisions, and other between-trial overhead and therefore does not measure total collection time per accepted demonstration. Informal operator observations linked teleoperation difficulties to the lack of direct contact feedback, particularly during precise grasping and object retention.}

\begin{figure*}[!tp]
\centering
\includegraphics[width=0.9\textwidth]{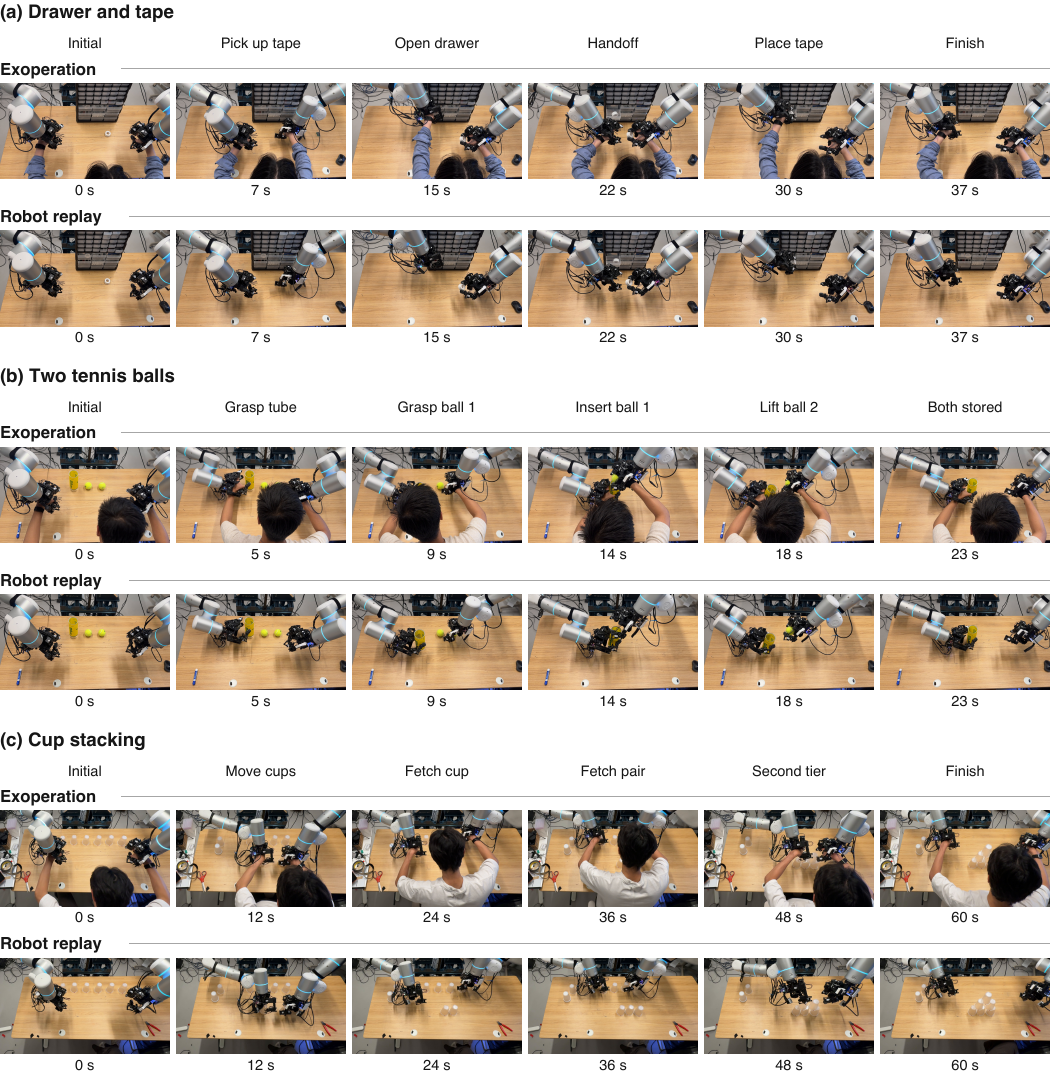}
\caption{Qualitative long-horizon replay results. Demonstrations (top) and successful robot replays (bottom) on the same hardware: (a) drawer-and-tape manipulation, (b) inserting two tennis balls into a tube, and (c) cup stacking. Six frame pairs per task show matching relative times after visual alignment using constant clip offsets, without time scaling.}
\label{fig:replay}
\end{figure*}

\subsection{Long-Horizon Replay}
A recorded demonstration is replayed by streaming its joint trajectory as position targets to the same arm and hand through the real-time control layer, without kinematic retargeting, after a smooth move to the initial pose. Figure~\ref{fig:replay} shows successful replays of three bimanual tasks: placing a roll of tape into a drawer and closing it, inserting two tennis balls into a tube, and stacking cups into a pyramid. The paired frame sequences provide a qualitative comparison of the demonstrated and replayed task progression.

\subsection{Policy Learning}
\noindent\textbf{Data and preprocessing.} The policy-learning experiments
use the right arm and hand. Each accepted demonstration contributes one
trajectory $\tau_i=\{(o_t,a_t)\}_{t=1}^{T_i}$ to the dataset
$\mathcal{D}=\{\tau_i\}$ on the common 25\,Hz grid of Sec.~\ref{sec:sensing}. The state
$q_t=(q_t^{\mathrm{arm}},q_t^{\mathrm{hand}})$ stacks the arm's seven
measured joint positions and the hand's eleven measured motor positions for
each recorded side; with a single side, $q_t\in\mathbb{R}^{7+11}$. The
observation is $o_t=(I_t^{\mathrm{front}},I_t^{\mathrm{wrist}},q_t)$ and
the action label is the next measured state, $a_t=q_{t+1}$. During teaching,
the operator physically guides the arm and backdrives the hand. We use
the recorded next joint positions as supervised targets for the policy.
We write the resulting
conditional visuomotor policy as $a_t\sim\pi_\theta(\cdot\mid o_t)$. The
front view is cropped to a fixed workspace window, so the operator never
appears in the training images; both views are then fitted to $640\times360$
with the aspect ratio preserved. During training the images are randomly
cropped to about 90\% of the frame and lightly color-jittered.

\noindent\textbf{Policy.} We train a Diffusion Policy for each of three
tasks: tennis ball picking, drawing a loop with a marker, and opening a
drawer to store a roll of tape. Each view is encoded by an
ImageNet-pretrained ResNet-18, and the two most recent observations condition
a 1-D U-Net denoiser. We sample a chunk of $H=56$ joint-position targets in
16 DDIM steps. The network predicts each target as an offset $\hat\delta_i$
from the current measured joint positions $q_t$. The target sent to the
controller is $\hat a_{t+i}=q_t+\hat\delta_i$. States and actions are normalized. We train for 40k steps with AdamW, batch size 32, and an exponential moving average of the weights. 

\begin{samepage}
\noindent\textbf{Results.} The policies are deployed through the same
real-time layer as replay. Table~\ref{tab:policy_learning} reports, for each
task, the number of training demonstrations, the total collection time and
the rollout success rate. The policies succeed in 8/10, 7/10 and 8/10
rollouts for tennis ball picking, loop drawing and drawer opening. Collecting
each training dataset took 66--82~min, excluding rest. Each policy trained in
one to two hours on a single RTX 5090, the same GPU used at deployment. 

\end{samepage}

\begin{table}[!htbp]
\centering
\caption{Policy learning from Exoperation demonstrations.}
\label{tab:policy_learning}
\footnotesize
\setlength{\tabcolsep}{4pt}
\renewcommand{\arraystretch}{1.1}
\begin{tabularx}{\columnwidth}{@{}Xccc@{}}
\toprule
Task & \shortstack{Demos\\(count)} & \shortstack{Time\\(min)} & \shortstack{Success\\(rollouts)} \\
\midrule
Tennis ball picking & 80 & 70 & 8/10 \\
Drawing a loop with a marker & 99 & 66 & 7/10 \\
Opening a drawer, storing tape & 62 & 82 & 8/10 \\
\bottomrule
\end{tabularx}
\par\vspace{6pt}
\begin{minipage}{\columnwidth}\footnotesize\raggedright
\textit{Note.} Demos counts Exoperation demonstrations used for training. Time is the total collection time for the training dataset, excluding rest time. Success is successful/attempted actual robot rollouts.
\end{minipage}
\end{table}

\section{Conclusion and Limitations}
\label{sec:conclusion}

\noindent\textbf{Limitations.} The hand's dexterity is constrained by servo size and linkage geometry. Accommodating both within each finger shell restricts abduction and adduction, and omitting an independently actuated distal interphalangeal (DIP) joint prevents independent fingertip curling. Linkage geometry and transmission losses also affect the torque delivered at each joint. Although the servos are backdrivable, their 288:1 gear reduction limits mechanical transparency and can obscure subtle contact cues, making fine manipulation more difficult for the operator. Shared wiring may cause voltage drops under simultaneous servo loading~\cite{robotis_daisy_chain}. Supply voltage, current/PWM limits, and thermal protection can constrain output; rated stall torque does not specify continuous torque in the assembled hand~\cite{robotis_xc330_m288}. We also observed greater linkage deformation for operators with larger hands. Such deformation can absorb finger motion without an equivalent change in motor-encoder angle, potentially introducing a discrepancy between the recorded joint trajectory and the physical motion of the finger shells. The evaluation also has protocol limitations. Different operators performed the Exoperation and teleoperation trials, so individual differences cannot be separated fully from interface effects. \review{Human-baseline timings were collected separately from the interface trials, so comparisons with human speed are descriptive rather than controlled. The $90^{\circ}$ continuous-task endpoint differs from POMDAR's original $360^{\circ}$ protocol, so the continuous-task score comparison with the published ORCA results is qualitative.}

\noindent\textbf{Conclusion.} We presented Exoperation, a wearable 11-DoF robot hand that serves as both a demonstration interface and the execution hardware, recording demonstrations directly in robot joint coordinates without kinematic retargeting. \review{In our adapted POMDAR evaluation, Exoperation achieved a pooled trial success rate of 94.7\% versus 10.0\% for teleoperation of the same robot, with successful attempts on 16 of 17 setups versus 7. Across the seven setups completed by both interfaces, the unweighted mean of per-setup successful-attempt completion time decreased from 41.3\,s to 15.7\,s, a reduction of approximately 62\%; equivalently, teleoperation took 2.6 times as long on this metric.} Qualitative long-horizon replays demonstrated trajectory reuse on the same hardware, while policies trained on Exoperation demonstrations achieved 70--80\% rollout success across three manipulation tasks. These results support direct physical teaching as a practical approach to collecting demonstrations for dexterous robot learning. Future work will improve mechanical transparency, dexterity, and hand fit, and compare downstream policy performance using demonstrations collected through different interfaces under matched protocols.

\noindent\textbf{Use of AI Tools.} An AI language model was used to edit grammar and phrasing; all content was written and verified by the authors.

\FloatBarrier
\bibliographystyle{IEEEtran}
\bibliography{references}

\begin{thebibliography}{10}
\providecommand{\url}[1]{#1}
\csname url@samestyle\endcsname
\providecommand{\newblock}{\relax}
\providecommand{\bibinfo}[2]{#2}
\providecommand{\BIBentrySTDinterwordspacing}{\spaceskip=0pt\relax}
\providecommand{\BIBentryALTinterwordstretchfactor}{4}
\providecommand{\BIBentryALTinterwordspacing}{\spaceskip=\fontdimen2\font plus
\BIBentryALTinterwordstretchfactor\fontdimen3\font minus
  \fontdimen4\font\relax}
\providecommand{\BIBforeignlanguage}[2]{{%
\expandafter\ifx\csname l@#1\endcsname\relax
\typeout{** WARNING: IEEEtran.bst: No hyphenation pattern has been}%
\typeout{** loaded for the language `#1'. Using the pattern for}%
\typeout{** the default language instead.}%
\else
\language=\csname l@#1\endcsname
\fi
#2}}
\providecommand{\BIBdecl}{\relax}
\BIBdecl

\bibitem{diffusionpolicy}
C.~Chi, S.~Feng, Y.~Du, Z.~Xu, E.~Cousineau, B.~Burchfiel, and S.~Song,
  ``Diffusion policy: Visuomotor policy learning via action diffusion,'' in
  \emph{Proceedings of Robotics: Science and Systems}, 2023.

\bibitem{aloha}
\BIBentryALTinterwordspacing
T.~Z. Zhao, V.~Kumar, S.~Levine, and C.~Finn, ``Learning fine-grained bimanual
  manipulation with low-cost hardware,'' \emph{Robotics: Science and Systems},
  2023. [Online]. Available: \url{https://arxiv.org/abs/2304.13705}
\BIBentrySTDinterwordspacing

\bibitem{umi}
\BIBentryALTinterwordspacing
C.~Chi, Z.~Xu, C.~Pan, E.~Cousineau, B.~Burchfiel, S.~Feng, R.~Tedrake, and
  S.~Song, ``Universal manipulation interface: In-the-wild robot teaching
  without in-the-wild robots,'' \emph{Robotics: Science and Systems}, 2024.
  [Online]. Available: \url{https://arxiv.org/abs/2402.10329}
\BIBentrySTDinterwordspacing

\bibitem{egodex}
\BIBentryALTinterwordspacing
R.~Hoque, P.~Huang, D.~J. Yoon, M.~Sivapurapu, and J.~Zhang, ``{EgoDex}:
  Learning dexterous manipulation from large-scale egocentric video,''
  \emph{International Conference on Learning Representations}, 2026. [Online].
  Available: \url{https://arxiv.org/abs/2505.11709}
\BIBentrySTDinterwordspacing

\bibitem{dexpilot}
\BIBentryALTinterwordspacing
A.~Handa, K.~Van~Wyk, W.~Yang, J.~Liang, Y.-W. Chao, Q.~Wan, S.~Birchfield,
  N.~Ratliff, and D.~Fox, ``{DexPilot}: Vision based teleoperation of dexterous
  robotic hand-arm system,'' \emph{IEEE International Conference on Robotics
  and Automation}, 2020. [Online]. Available:
  \url{https://arxiv.org/abs/1910.03135}
\BIBentrySTDinterwordspacing

\bibitem{bunny}
\BIBentryALTinterwordspacing
R.~Ding, Y.~Qin, J.~Zhu, C.~Jia, S.~Yang, R.~Yang, X.~Qi, and X.~Wang,
  ``{Bunny-VisionPro}: Real-time bimanual dexterous teleoperation for imitation
  learning,'' \emph{IEEE/RSJ International Conference on Intelligent Robots and
  Systems}, 2025. [Online]. Available: \url{https://arxiv.org/abs/2407.03162}
\BIBentrySTDinterwordspacing

\bibitem{dexcap}
\BIBentryALTinterwordspacing
C.~Wang, H.~Shi, W.~Wang, R.~Zhang, L.~Fei-Fei, and C.~K. Liu, ``{DexCap}:
  Scalable and portable mocap data collection system for dexterous
  manipulation,'' \emph{arXiv preprint arXiv:2403.07788}, 2024. [Online].
  Available: \url{https://arxiv.org/abs/2403.07788}
\BIBentrySTDinterwordspacing

\bibitem{dexumi}
\BIBentryALTinterwordspacing
M.~Xu, H.~Zhang, Y.~Hou, Z.~Xu, L.~Fan, M.~Veloso, and S.~Song, ``{DexUMI}:
  Using human hand as the universal manipulation interface for dexterous
  manipulation,'' \emph{Conference on Robot Learning}, 2025. [Online].
  Available: \url{https://proceedings.mlr.press/v305/xu25b.html}
\BIBentrySTDinterwordspacing

\bibitem{dexop}
\BIBentryALTinterwordspacing
H.-S. Fang, B.~Romero, Y.~Xie, A.~Hu, B.-R. Huang, J.~Alvarez, M.~Kim,
  G.~Margolis, K.~Anbarasu, M.~Tomizuka, E.~Adelson, and P.~Agrawal, ``{DEXOP}:
  A device for robotic transfer of dexterous human manipulation,'' \emph{arXiv
  preprint arXiv:2509.04441}, 2025. [Online]. Available:
  \url{https://arxiv.org/abs/2509.04441}
\BIBentrySTDinterwordspacing

\bibitem{dexexo}
\BIBentryALTinterwordspacing
A.~Zhu, M.~Zhu, B.~J. Kim, J.~V. S.~H. Ramos, Y.~Shi, Y.~Wu, R.~Dhar, F.~Yang,
  R.~Hou, H.~Fang, Q.~Wang, Y.~Cui, and D.~W. Hong, ``{DexEXO}: A
  wearability-first dexterous exoskeleton for operator-agnostic demonstration
  and learning,'' \emph{arXiv preprint arXiv:2603.17323}, 2026. [Online].
  Available: \url{https://arxiv.org/abs/2603.17323}
\BIBentrySTDinterwordspacing

\bibitem{realdexumi}
\BIBentryALTinterwordspacing
C.~Xu, Y.~Jiang, J.~Huan, Y.~Fu, H.~Zhou, W.~Yuan, J.~Yu, W.~Zhang, H.~Yuan,
  and Z.~Lu, ``{RealDexUMI}: A wearable universal manipulation interface for
  dexterous robot learning,'' \emph{arXiv preprint arXiv:2606.06033}, 2026.
  [Online]. Available: \url{https://arxiv.org/abs/2606.06033}
\BIBentrySTDinterwordspacing

\bibitem{pomdar}
\BIBentryALTinterwordspacing
D.~Liconti, Y.~Zhou, Y.~Toshimitsu, R.~Hinchet, and R.~K. Katzschmann, ``A
  benchmark of dexterity for anthropomorphic robotic hands,'' \emph{arXiv
  preprint arXiv:2604.09294}, 2026. [Online]. Available:
  \url{https://arxiv.org/abs/2604.09294}
\BIBentrySTDinterwordspacing

\bibitem{egoexo4d}
\BIBentryALTinterwordspacing
K.~Grauman, A.~Westbury, L.~Torresani, K.~Kitani, J.~Malik \emph{et~al.},
  ``{Ego-Exo4D}: Understanding skilled human activity from first- and
  third-person perspectives,'' \emph{IEEE/CVF Conference on Computer Vision and
  Pattern Recognition}, 2024. [Online]. Available:
  \url{https://arxiv.org/abs/2311.18259}
\BIBentrySTDinterwordspacing

\bibitem{hamer}
\BIBentryALTinterwordspacing
G.~Pavlakos, D.~Shan, I.~Radosavovic, A.~Kanazawa, D.~Fouhey, and J.~Malik,
  ``Reconstructing hands in {3D} with transformers,'' \emph{IEEE/CVF Conference
  on Computer Vision and Pattern Recognition}, 2024. [Online]. Available:
  \url{https://arxiv.org/abs/2312.05251}
\BIBentrySTDinterwordspacing

\bibitem{hamer_egoexo}
\BIBentryALTinterwordspacing
------, ``{HaMeR}: Hand mesh recovery for the {Ego-Exo4D} hand pose
  challenge,'' Technical report, 2024. [Online]. Available:
  \url{https://www.cs.utexas.edu/~pavlakos/hamer/resources/egoexo4d_challenge.pdf}
\BIBentrySTDinterwordspacing

\bibitem{anyteleop}
\BIBentryALTinterwordspacing
Y.~Qin, W.~Yang, B.~Huang, K.~Van~Wyk, H.~Su, X.~Wang, Y.-W. Chao, and D.~Fox,
  ``{AnyTeleop}: A general vision-based dexterous robot arm-hand teleoperation
  system,'' \emph{Robotics: Science and Systems}, 2023. [Online]. Available:
  \url{https://arxiv.org/abs/2307.04577}
\BIBentrySTDinterwordspacing

\bibitem{television}
\BIBentryALTinterwordspacing
X.~Cheng, J.~Li, S.~Yang, G.~Yang, and X.~Wang, ``{Open-TeleVision}:
  Teleoperation with immersive active visual feedback,'' \emph{arXiv preprint
  arXiv:2407.01512}, 2024. [Online]. Available:
  \url{https://arxiv.org/abs/2407.01512}
\BIBentrySTDinterwordspacing

\bibitem{dexh2r}
\BIBentryALTinterwordspacing
S.~Zhao, X.~Zhu, Y.~Chen, C.~Li, L.~Xie, X.~Zhang, M.~Ding, and M.~Tomizuka,
  ``{DexH2R}: Task-oriented dexterous manipulation from human to robots,''
  \emph{IEEE/ASME Transactions on Mechatronics}, 2025. [Online]. Available:
  \url{https://arxiv.org/abs/2411.04428}
\BIBentrySTDinterwordspacing

\bibitem{dexmachina}
\BIBentryALTinterwordspacing
Z.~Mandi, Y.~Hou, D.~Fox, Y.~Narang, A.~Mandlekar, and S.~Song, ``{DexMachina}:
  Functional retargeting for bimanual dexterous manipulation,'' \emph{arXiv
  preprint arXiv:2505.24853}, 2025. [Online]. Available:
  \url{https://arxiv.org/abs/2505.24853}
\BIBentrySTDinterwordspacing

\bibitem{hiro}
\BIBentryALTinterwordspacing
D.~Wei and H.~Xu, ``A wearable robotic hand for hand-over-hand imitation
  learning,'' \emph{IEEE International Conference on Robotics and Automation},
  2024. [Online]. Available: \url{https://arxiv.org/abs/2309.14860}
\BIBentrySTDinterwordspacing

\bibitem{mile}
\BIBentryALTinterwordspacing
J.~Du, J.~Ren, Q.~Yu, N.~Zhang, Y.~Deng, X.~Wei, Y.~Liu, G.~Gu, and X.~Zhu,
  ``{MILE}: A mechanically isomorphic hand exoskeleton and visuotactile robotic
  hand for data collection in dexterous manipulation,'' \emph{arXiv preprint
  arXiv:2512.00324}, 2025. [Online]. Available:
  \url{https://arxiv.org/abs/2512.00324}
\BIBentrySTDinterwordspacing

\bibitem{dexmouse}
\BIBentryALTinterwordspacing
J.~Koh, H.~Jung, N.~Kim, W.~Ko, and C.~Nam, ``{DEX-Mouse}: A low-cost portable
  and universal interface with force feedback for data collection of dexterous
  robotic hands,'' \emph{arXiv preprint arXiv:2604.15013}, 2026. [Online].
  Available: \url{https://arxiv.org/abs/2604.15013}
\BIBentrySTDinterwordspacing

\bibitem{leap}
\BIBentryALTinterwordspacing
K.~Shaw, A.~Agarwal, and D.~Pathak, ``{LEAP} hand: Low-cost, efficient, and
  anthropomorphic hand for robot learning,'' \emph{Robotics: Science and
  Systems}, 2023. [Online]. Available: \url{https://arxiv.org/abs/2309.06440}
\BIBentrySTDinterwordspacing

\bibitem{ruka}
\BIBentryALTinterwordspacing
A.~Zorin, I.~Guzey, B.~Yan, A.~Iyer, L.~Kondrich, N.~X. Bhattasali, and
  L.~Pinto, ``{RUKA}: Rethinking the design of humanoid hands with learning,''
  \emph{arXiv preprint arXiv:2504.13165}, 2025. [Online]. Available:
  \url{https://arxiv.org/abs/2504.13165}
\BIBentrySTDinterwordspacing

\bibitem{orca}
\BIBentryALTinterwordspacing
C.~C. Christoph, M.~Eberlein, F.~Katsimalis, A.~Roberti, A.~Sympetheros, M.~R.
  Vogt, D.~Liconti, C.~Yang, B.~G. Cangan, R.~J. Hinchet, and R.~K.
  Katzschmann, ``{ORCA}: An open-source, reliable, cost-effective,
  anthropomorphic robotic hand for uninterrupted dexterous task learning,''
  \emph{IEEE/RSJ International Conference on Intelligent Robots and Systems},
  2025. [Online]. Available: \url{https://arxiv.org/abs/2504.04259}
\BIBentrySTDinterwordspacing

\bibitem{kwon2021multittach}
\BIBentryALTinterwordspacing
N.~Kwon, H.~Deshpande, M.~K. Hasan, A.~Darnal, and J.~Kim, ``Multi-ttach:
  Techniques to enhance multi-material attachments in low-cost {FDM} 3d
  printing,'' in \emph{Symposium on Computational Fabrication}, ser. SCF
  '21.\hskip 1em plus 0.5em minus 0.4em\relax Association for Computing
  Machinery, Oct. 2021, pp. 1--16. [Online]. Available:
  \url{https://doi.org/10.1145/3485114.3485116}
\BIBentrySTDinterwordspacing

\bibitem{robotis_daisy_chain}
\BIBentryALTinterwordspacing
{ROBOTIS}, ``Powering large {DYNAMIXEL} daisy chains: What you need to know,''
  ROBOTIS AMERICA technical documentation, Dec. 2025, published December 31,
  2025; accessed September 14, 2026. [Online]. Available:
  \url{https://robotis.us/blogs/robotis-ir-pr-blog/tech-tips-powering-large-dynamixel-daisy-chains-what-you-need-to-know}
\BIBentrySTDinterwordspacing

\bibitem{robotis_xc330_m288}
\BIBentryALTinterwordspacing
------, ``{XC330-M288-T}: Specifications and control table,'' ROBOTIS e-Manual,
  accessed September 14, 2026. [Online]. Available:
  \url{https://emanual.robotis.com/docs/en/dxl/x/xc330-m288/}
\BIBentrySTDinterwordspacing

\end{thebibliography}
\end{document}